\documentclass[letterpaper]{article} 
\usepackage{aaai2027}  
\usepackage[hyphens]{url}  
\usepackage{graphicx} 
\usepackage{natbib}  
\usepackage{caption} 
\usepackage{amsmath,amssymb,amsfonts}
\usepackage{booktabs}
\usepackage{multirow}
\usepackage{makecell}
\usepackage{array}
\usepackage{xspace}
\usepackage{pifont}

\newcommand{\method}{FALD-Stereo\xspace}
\newcommand{\cmark}{\ding{51}}

\title{FALD-Stereo: Frequency-Aware Low-Rank Distillation for Efficient Stereo Matching}
\author{Ao Xu, Junlong Qiu\corresponding}
\affiliations{
Shanghai Research Institute for Intelligent Autonomous Systems, Tongji University\\
Shanghai, China\\
aoxu@tongji.edu.cn, 2512019@tongji.edu.cn
}

\begin{document}

\maketitle

\begin{abstract}
Lightweight stereo matching networks use efficient 2D aggregation but have limited context for disparity boundaries and weakly textured regions. Stereo foundation models provide stronger priors at a computational cost that limits real-time deployment. We propose \method, a frequency-aware low-rank distillation framework for efficient stereo matching. Image-high-pass-guided spatial masks route the correlation volume into complementary detail and context branches. A shallow detail branch preserves boundary-sensitive cues, while pooled key/value attention at the context bottleneck captures long-range dependencies. Selective offline distillation uses cached predictions from frozen stereo and monocular teachers. Cross-teacher agreement gates residual and ordinal supervision at pixels with low stereo confidence and stable monocular structure, alongside ground-truth supervision. Teachers are absent from inference. \method obtains 0.48 EPE and 1.99\% Bad 3.0 on Scene Flow and 1.72\% D1-all on KITTI 2015. The student uses 34G MACs and runs in 19 ms at KITTI resolution on RTX 3090, offering a favorable accuracy--efficiency trade-off among representative lightweight real-time baselines.
\end{abstract}

\section{Introduction}

Stereo matching recovers metric depth from calibrated passive cameras for autonomous driving, robotics, and embodied systems. Accurate, efficient prediction remains difficult at thin structures, occlusions, reflective surfaces, and weak texture.

Heavy 3D regularization~\cite{kendall2017gcnet,guo2019gwcnet} and recurrent refinement~\cite{lipson2021raftstereo,xu2023igev} improve accuracy at a deployment cost. Lightweight matching~\cite{khamis2018stereonet,duggal2019deeppruner} and efficient 2D aggregation~\cite{xu2020aanet,guo2024lightstereo} reduce latency, but limited context still weakens boundary preservation and ambiguous-region matching.

BANet~\cite{xu2025banet} already separates detailed and smooth regions. Lightweight stereo can benefit from two additional signals: image-high-pass cues for spatial routing and geometric priors from foundation models~\cite{wen2025foundationstereo,wen2025fastfoundationstereo}. Deploying the latter directly remains expensive.

We therefore propose \method, a \textbf{F}requency-\textbf{A}ware \textbf{L}ow-rank \textbf{D}istillation framework. \method routes the correlation volume to detail and context branches using image-high-pass-guided spatial attention, processes the branches asymmetrically, and uses frozen foundation priors to create offline training caches. A shallow high-frequency branch preserves boundaries, while Linformer-inspired pooled-KV attention~\cite{wang2020linformer} gives the low-frequency branch broader context. Cross-teacher agreement routing transfers teacher signals only where stereo confidence is low, monocular structure is stable, and the teachers agree. The deployed model is compact and teacher-free, and offline cache generation is excluded from student latency.

The main contributions are summarized as follows:
\begin{itemize}
    \item We propose a frequency-guided lightweight stereo architecture that spatially routes the cost volume into complementary detail and context branches and aggregates them asymmetrically for detail preservation and contextual reasoning.
    \item We introduce a frozen-teacher, offline-cache selective distillation scheme that routes residual and ordinal supervision only to informative ambiguous pixels, instead of densely imitating the teacher.
    \item We keep the deployed model lightweight and teacher-free, and report student-only accuracy, parameter, MAC, and runtime measurements on Scene Flow, KITTI, Middlebury, and ETH3D.
\end{itemize}

\begin{figure*}[!t]
    \centering
    \includegraphics[width=1.0\textwidth]{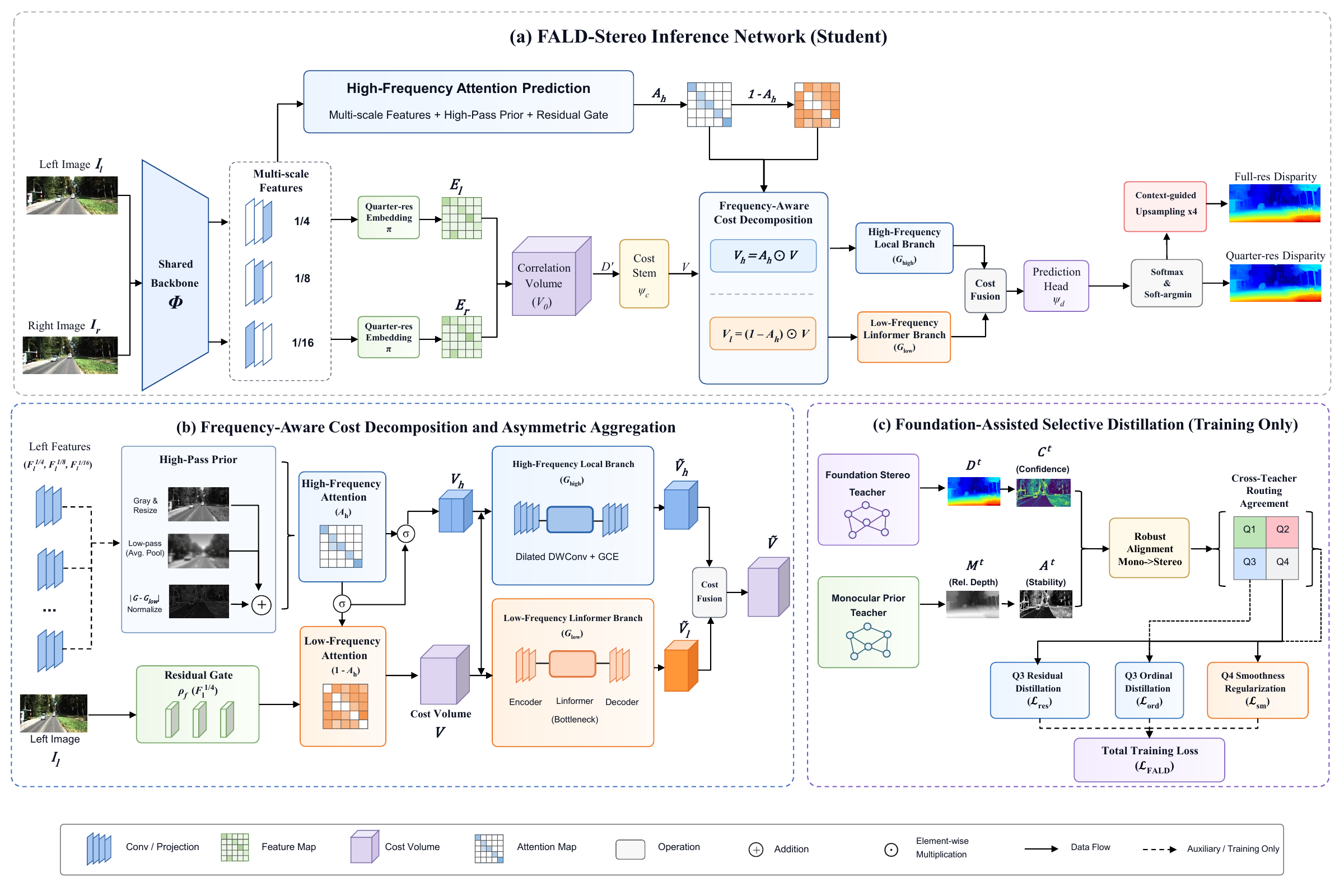}
    \caption{Overview of \method: (a) the teacher-free inference network; (b) high-pass-guided spatial cost routing and asymmetric aggregation; (c) offline teacher-assisted training. Ground-truth supervision remains active throughout training.}
    \label{fig:fald_overview}
\end{figure*}

\begin{figure}[t]
    \centering
    \includegraphics[width=\columnwidth]{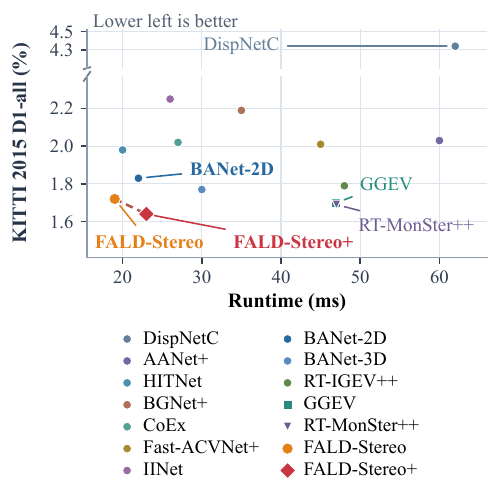}
    \caption{Accuracy--runtime trade-off on KITTI 2015 (lower-left is better).}
    \label{fig:intro_radar}
\end{figure}

\section{Related Work}

Learning-based stereo has progressed from cost-volume regularization~\cite{kendall2017gcnet,chang2018psmnet,guo2019gwcnet,zhang2019ganet,gu2020cascade,shen2021cfnet,shen2022pcw,xu2022acvnet,xu2024acvnet,cheng2024coatrs} to recurrent refinement~\cite{lipson2021raftstereo,li2022crestereo,xu2023igev,xu2025igevpp,xu2024selectivestereo}. Efficient stereo reduces cost-volume resolution, prunes search ranges, or adopts mobile-friendly aggregation~\cite{khamis2018stereonet,duggal2019deeppruner,xu2021bgnet,bangunharcana2021coex,xu2020aanet,tankovich2021hitnet,shamsafar2022mobilestereonet,li2024iinet,guo2024lightstereo}. BANet~\cite{xu2025banet} separates detailed and smooth regions. MAFNet~\cite{xu2026mafnet} uses RFFT-based filtering and joint high/low-volume attention; \method uses image-high-pass spatial routing and restricts pooled-KV attention to the context bottleneck.

Foundation stereo and monocular depth models provide strong scene priors~\cite{wen2025foundationstereo,yang2024depthanythingv2}; Stereo Anywhere, MonSter, and DEFOM integrate monocular priors into stereo estimation~\cite{bartolomei2025stereoanywhere,cheng2025monster,jiang2025defom}. ZeroStereo generates stereo training pairs from single images~\cite{wang2025zerostereo}, and AIO-Stereo transfers knowledge from multiple vision foundation models~\cite{zhou2025allinone}. Distillation~\cite{hinton2015distillation} also supports model compression, as in Fast-FoundationStereo~\cite{wen2025fastfoundationstereo}. Domain-generalized stereo learns robust representations~\cite{zhang2020domaininvariant,rao2023masked,chang2023hvt} or exploits foundation features and monocular cues~\cite{zhang2024foundationdg,yao2025fusion}. \method instead routes offline output-level supervision to a teacher-free 2D student, complementing recurrent feature selection~\cite{xu2024selectivestereo} and test-time monocular fusion~\cite{cheng2025monster,yao2025fusion}.

\section{Method}

\subsection{Overview}

As illustrated in Fig.~\ref{fig:fald_overview}, the deployed model is a lightweight stereo student, while frozen foundation stereo and monocular priors are used only before and during training. Given a rectified pair \((I_l,I_r)\), the student predicts \(\hat{D}=S_{\theta}(I_l,I_r)\). We denote the ground-truth disparity by \(D^{\star}\), the maximum disparity by \(D_{\max}\), and the valid mask by \(\Omega_{gt}=\{p:0<D^{\star}(p)<D_{\max}\}\). The masked Smooth-\(L_1\) loss is
\begin{equation}
\rho(X,Y;\Omega)=\frac{1}{|\Omega|+\epsilon}
\sum_{p\in\Omega}\operatorname{SmoothL1}\big(X(p)-Y(p)\big),
\label{eq:rho}
\end{equation}
where \(p\) is a pixel and \(\epsilon\) avoids division by zero.

\subsection{Lightweight Stereo Student}

\paragraph{Feature Extraction and Cost Volume Construction.}

The student follows the standard stereo pipeline while avoiding heavy inference-time operations. A shared lightweight backbone extracts multi-scale features and projects quarter-resolution features into matching embeddings:
\begin{equation}
\begin{aligned}
\{F_l^s\}_{s\in\mathcal{S}}&=\Phi(I_l),\quad
\{F_r^s\}_{s\in\mathcal{S}}=\Phi(I_r),\\
E_l&=\pi(F_l^{1/4}),\quad E_r=\pi(F_r^{1/4}),
\end{aligned}
\label{eq:features}
\end{equation}
where \(\mathcal{S}=\{1/4,1/8,1/16\}\). Let \(H'=H/4\), \(W'=W/4\), and \(D'=D_{\max}/4\). A 2D correlation volume is constructed along the disparity dimension and then passed through a shallow stem:
\begin{equation}
\begin{aligned}
V_0(d,x,y)&=\frac{1}{C_e}\sum_{c=1}^{C_e}
E_l^c(x,y)E_r^c(x-d,y),\quad d<D',\\
V&=\psi_c(V_0),
\end{aligned}
\label{eq:corr_volume}
\end{equation}
where \(C_e\) is the embedding channel number.

\paragraph{Supervised Training Anchor.}

Following the two-scale supervision commonly used in efficient stereo networks, we supervise the context-upsampled prediction \(\hat{D}_{up}\) and a bilinearly upsampled auxiliary prediction \(\hat{D}_{lin}\):
\begin{equation}
\mathcal{L}_{sup}=\lambda_{up}\rho(\hat{D}_{up},D^{\star};\Omega_{gt})
+\lambda_{lin}\rho(\hat{D}_{lin},D^{\star};\Omega_{gt}).
\label{eq:sup_loss}
\end{equation}
This term anchors all variants, while later teacher losses act only as auxiliary regularizers.

\subsection{Frequency-Guided Spatial Cost Routing}

\paragraph{Baseline High-Frequency Attention.}

Following BANet-style bilateral aggregation, we first predict a baseline high-frequency attention map from multi-scale left-image features:
\begin{equation}
A_h^0=\sigma\!\left(\psi_a\!\left(
[g_4(F_l^{1/4}),\uparrow g_8(F_l^{1/8}),\uparrow g_{16}(F_l^{1/16})]
\right)\right),
\label{eq:base_attn}
\end{equation}
where \(g_s(\cdot)\) denotes a lightweight projection, \(\uparrow\) denotes upsampling, and \(\psi_a\) is the attention head.

\paragraph{Explicit High-Pass Prior.}

To expose frequency structure more explicitly, we extract a cheap high-pass prior from the left image:
\begin{equation}
\begin{aligned}
G&=\operatorname{Resize}(\operatorname{Gray}(I_l),H',W'),\\
H_f&=\operatorname{Norm}\big(|G-B(G)|\big).
\end{aligned}
\label{eq:highpass}
\end{equation}
To avoid overreacting to texture, a residual feature gate \(R_f=\rho_f(F_l^{1/4})\) is learned from the left feature.

\paragraph{Cost Split.}

The final frequency-aware attention is obtained by residual logit modulation:
\begin{equation}
\begin{aligned}
A_h&=\sigma\!\left(\operatorname{logit}(\operatorname{clip}(A_h^0))
+\alpha H_f+\beta R_f\right),\\
A_l&=1-A_h,
\end{aligned}
\label{eq:freq_attn}
\end{equation}
with \(\alpha\) and \(\beta\) initialized to zero. The attention maps spatially allocate the cost volume to detail and context branches:
\begin{equation}
V_h=A_h\odot V,\qquad V_l=A_l\odot V,
\label{eq:cost_split}
\end{equation}
The masks satisfy $V_h+V_l=V$. Here, frequency guidance denotes spatial routing biased by image high-pass responses; no spectral transform is applied.

\begin{figure*}[!t]
    \centering
    \includegraphics[width=1.0\textwidth]{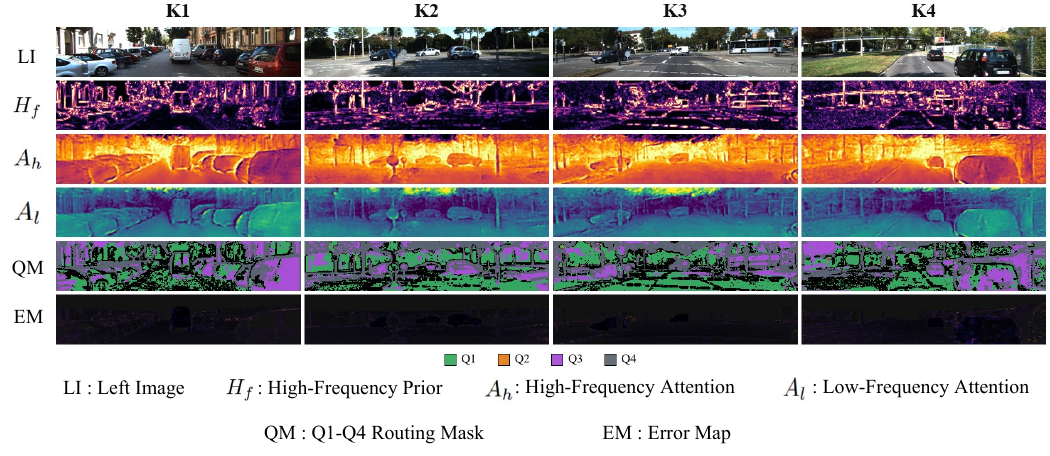}
    \caption{Visualization of frequency-aware cost decomposition and cross-teacher routing. High-frequency attention concentrates on boundaries and local texture transitions, while low-frequency attention covers smoother ambiguous regions. The routing mask highlights the pixels used for selective teacher-assisted training.}
    \label{fig:vis_masks}
\end{figure*}

\subsection{Asymmetric Low-Rank Cost Aggregation}

The two cost components are aggregated by different branches:
\begin{equation}
\tilde{V}_h=\mathcal{G}_{high}(V_h,F_l),\qquad
\tilde{V}_l=\mathcal{G}_{low}(V_l,F_l).
\label{eq:asym_agg}
\end{equation}
The high-frequency branch stays local to avoid over-smoothing, whereas the low-frequency branch uses a larger receptive field for ambiguous smooth regions.

\paragraph{Low-Frequency Branch with Pooled-KV Attention.}

The low-frequency branch uses an encoder-decoder aggregation path whose encoder progressively reduces spatial resolution:
\begin{equation}
X_0=\mathcal{B}_0(V_l),\quad
X_1=\mathcal{B}_1(\downarrow X_0),\quad
X_b=\mathcal{B}_2(\downarrow X_1),
\label{eq:low_encoder}
\end{equation}
where \(\mathcal{B}_i\) denotes MobileNetV2-style inverted residual blocks~\cite{sandler2018mobilenetv2} and \(X_b\) is the bottleneck feature. We insert low-rank attention only at this bottleneck. The normalized bottleneck feature is flattened into \(N=H_bW_b\) tokens, and a pooled source provides \(k=r^2\ll N\) key/value tokens:
\begin{equation}
Z=\operatorname{Flatten}(\operatorname{BN}(X_b)),\qquad
S=\operatorname{Pool}_{r\times r}(Z).
\label{eq:tokens}
\end{equation}
The query, key, and value matrices are
\begin{equation}
\begin{aligned}
Q&=ZW_q,\\
K&=SW_k,\qquad V_a=SW_v.
\end{aligned}
\label{eq:qkv}
\end{equation}
The low-rank attention output is
\begin{equation}
O=\operatorname{softmax}\!\left(\frac{QK^{\top}}{\sqrt{d_h}}\right)V_aW_o.
\label{eq:lr_attn}
\end{equation}
This costs \(O(NkC_b)\) instead of \(O(N^2C_b)\) for full self-attention. The attention and feed-forward paths are zero-gated, and the decoder restores the cost resolution:
\begin{equation}
\begin{aligned}
X_b'&=X_b+\gamma_a\operatorname{Reshape}(O),\\
Y_b&=X_b'+\gamma_f\operatorname{FFN}(X_b'),\\
\tilde{V}_l&=\mathcal{D}_{low}(Y_b,X_1,X_0).
\end{aligned}
\label{eq:low_update}
\end{equation}
Both \(\gamma_a\) and \(\gamma_f\) are initialized to zero.

\paragraph{High-Frequency Detail Branch.}

The high-frequency branch uses shallow local aggregation. A zero-gated dilated depthwise path slightly enlarges the receptive field, and left-image guidance modulates the high-frequency cost feature:
\begin{equation}
\begin{aligned}
U'&=\mathcal{M}_{h}(V_h)+\eta\chi(\mathcal{M}_{h}(V_h)),\\
\tilde{V}_h&=\operatorname{Conv}_{1\times1}\big(\operatorname{GCE}(U',F_l^{1/4})\big),
\end{aligned}
\label{eq:high_branch}
\end{equation}
where \(\eta\) is initialized to zero and \(\chi\) is a dilated depthwise convolution followed by a \(1\times1\) projection.

\paragraph{Cost Fusion and Disparity Regression.}

The two aggregated cost volumes are fused with the same frequency attention maps:
\begin{equation}
\tilde{V}=A_h\odot\tilde{V}_h+A_l\odot\tilde{V}_l.
\label{eq:cost_fusion}
\end{equation}
The fused representation is mapped to disparity logits:
\begin{equation}
P(d,x,y)=\operatorname{softmax}_{d}\big(\psi_d(\tilde{V})/\tau\big).
\label{eq:prob}
\end{equation}
The quarter-resolution disparity is regressed by soft-argmin and converted to full resolution:
\begin{equation}
\hat{d}(x,y)=\sum_{d=0}^{D'-1}d\,P(d,x,y),\qquad
\hat{D}_{up}=\mathcal{U}(4\hat{d},F_l^{1/4},I_l).
\label{eq:disp_regress}
\end{equation}

\subsection{Foundation-Assisted Selective Distillation}

\paragraph{Offline Teacher Prior Cache.}

Rather than deploy a heavy teacher or imitate it densely, we use frozen teacher models only as offline training evidence. For each training pair, we pre-compute a cache \(\mathcal{T}=\{D^t,C^t,M^t,A^t\}\), where \(D^t\) is the foundation stereo disparity, \(C^t\) its confidence, \(M^t\) a monocular relative depth prior, and \(A^t\) a monocular local stability score. We use frozen official FoundationStereo (\texttt{23-51-11/model\_best\_bp2.pth}) and Depth Anything V2-Large (\texttt{depth\_anything\_v2\_vitl.pth}) checkpoints. The cache is generated before student optimization and is absent from inference. Since monocular depth is not metric, we infer an orientation \(s\in\{-1,+1\}\) and normalize it by robust statistics:
\begin{equation}
\bar{M}(p)=\frac{sM^t(p)-\operatorname{med}(sM^t)}
{\operatorname{MAD}(sM^t)+\epsilon}.
\label{eq:mono_norm}
\end{equation}
For agreement checking, the normalized monocular map is aligned to the stereo-teacher disparity scale:
\begin{equation}
\tilde{M}(p)=\operatorname{med}(D^t)+\operatorname{MAD}(D^t)\bar{M}(p).
\label{eq:mono_align}
\end{equation}
The orientation $s$ follows the sign of the mono--stereo Spearman correlation on confident stereo pixels, with zero mapped to $+1$. Thus, $\bar M$ provides ordinal cues and $\tilde M$ checks agreement. Global median/MAD alignment adjusts scale and offset; local distortions and incorrect ranks can remain.

\paragraph{Cross-Teacher Agreement Routing.}

Stereo confidence is $C^t=\exp(-0.5e_{LR}/1.0-0.5e_{\rm aug}/0.5)$, where $e_{LR}$ is left--right disparity inconsistency and $e_{\rm aug}$ is median deviation under shared weak photometric perturbations. Monocular stability is $A^t=\exp(-e_m/0.15)$, where $e_m$ is median dispersion across independently median/MAD-normalized predictions. We use $\tau_s=\tau_m=0.70$ and $\tau_a=0.10$, and define
\begin{equation}
\begin{aligned}
H_s&=\mathbb{1}[C^t\ge\tau_s],\quad
H_m=\mathbb{1}[A^t\ge\tau_m],\\
G&=\mathbb{1}\!\left[|\tilde{M}-D^t|\le\tau_a\max(D^t,1)\right].
\end{aligned}
\label{eq:routing_masks}
\end{equation}
Over the valid distillation region \(\Omega=\Omega_{gt}\cap\Omega_t\), we define four routing masks:
\begin{equation}
\begin{aligned}
Q_1&=H_s\land H_m\land G\land\Omega, &
Q_2&=H_s\land H_m\land\neg G\land\Omega,\\
Q_3&=\neg H_s\land H_m\land G\land\Omega, &
Q_4&=\neg H_s\land\neg H_m\land\Omega.
\end{aligned}
\label{eq:quadrants}
\end{equation}
Distillation acts on $Q_3$, where stereo confidence is low, the monocular prior is stable, and the teachers agree. Agreement filters conflicts but cannot guarantee correctness; Eq.~\ref{eq:sup_loss} remains active. $Q_1$ is largely redundant, $Q_2$ receives no teacher loss, and $Q_4$ receives weak smoothness. These masks are not exhaustive: $Q_0=\Omega\setminus\bigcup_{i=1}^4Q_i$ retains GT-only supervision.

\paragraph{Selective Distillation Objective.}

The residual distillation term transfers metric stereo-teacher disparity only inside \(Q_3\):
\begin{equation}
\mathcal{L}_{res}^{Q_3}=\rho(\hat{D}_{up},D^t;Q_3).
\label{eq:res_loss}
\end{equation}
The ordinal term samples valid pairs \((p_i,p_j)\in\mathcal{P}_{Q_3}\) and uses the normalized monocular prior as a ranking cue:
\begin{equation}
\mathcal{L}_{ord}^{Q_3}=\frac{1}{|\mathcal{P}_{Q_3}|+\epsilon}
\sum_{(i,j)}\max\big(0,m-s_{ij}\Delta\hat{D}_{ij}\big),
\label{eq:ord_loss}
\end{equation}
where \(s_{ij}=\operatorname{sgn}(\bar{M}(p_i)-\bar{M}(p_j))\) and \(\Delta\hat{D}_{ij}=\hat{D}_{up}(p_i)-\hat{D}_{up}(p_j)\). For \(Q_4\), we apply a compact edge-aware smoothness loss:
\begin{equation}
\mathcal{L}_{sm}^{Q_4}=\frac{1}{|Q_4|+\epsilon}
\sum_{p\in Q_4}\sum_{u\in\{x,y\}}|\nabla_u\hat{D}_{up}(p)|e^{-\alpha_I|\nabla_u I_l(p)|}.
\label{eq:smooth_loss}
\end{equation}
The final training objective is
\begin{equation}
\mathcal{L}_{FALD}=\mathcal{L}_{sup}
+\lambda_{res}\mathcal{L}_{res}^{Q_3}
+\lambda_{ord}\mathcal{L}_{ord}^{Q_3}
+\lambda_{sm}\mathcal{L}_{sm}^{Q_4}.
\label{eq:final_loss}
\end{equation}
This objective separates where to trust a teacher from what target to regress.

\paragraph{Optional Sparse Refinement.}
We also define an enhanced variant, \method\({}^{+}\), with a compact ambiguity-aware residual refiner:
\begin{equation}
\hat{D}^{+}=\hat{D}_{up}+\sigma(\operatorname{up}(Z_{\rm amb}))\odot
\Delta_{\max}\tanh(R_{\psi}(\hat{D}_{up},I_l,I_r)).
\label{eq:refine}
\end{equation}
The ambiguity logits $Z_{\rm amb}$ are supervised with binary cross entropy against $\operatorname{down}(Q_3)$, independently of the bottleneck tokens $Z$. At inference, FALD uses the student alone and FALD$^+$ additionally uses the refiner; neither variant loads teacher caches.

\begin{figure*}[!t]
    \centering
   \includegraphics[width=1.0\textwidth]{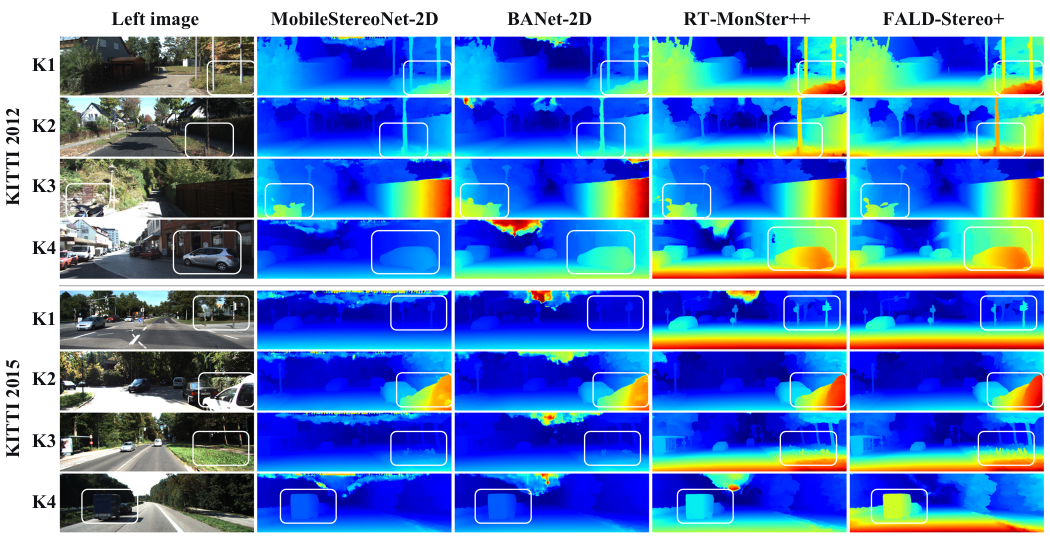}
    \caption{Qualitative comparison on KITTI 2012 and KITTI 2015. FALD$^+$ produces sharper boundaries and more coherent road/vehicle disparities than the lightweight 2D baseline.}
    \label{fig:qual_kitti}
\end{figure*}

\begin{table*}[!t]
\centering

{
\small
\setlength{\tabcolsep}{3pt}
\begin{tabular}{lcccccccccc}
\toprule
\multirow{2}{*}{Method}
& \multicolumn{6}{c}{KITTI 2012}
& \multicolumn{3}{c}{KITTI 2015} & \multirow{2}{*}{Time} \\
\cmidrule(lr){2-7}
\cmidrule(lr){8-10}
& 3-noc & 3-all & 4-noc & 4-all & EPE-noc & EPE-all
& D1-bg & D1-fg & D1-all & \\
\midrule
DispNetC~\cite{mayer2016sceneflow} & 4.11 & 4.65 & 2.77 & 3.20 & 0.9 & 1.0 & 4.32 & 4.41 & 4.34 & 62 \\
AANet+~\cite{xu2020aanet} & 1.55 & 2.04 & 1.20 & 1.58 & \textbf{0.4} & 0.5 & 1.65 & 3.96 & 2.03 & 60 \\
HITNet~\cite{tankovich2021hitnet} & 1.41 & 1.89 & 1.14 & 1.53 & \textbf{0.4} & 0.5 & 1.74 & 3.20 & 1.98 & 20 \\
BGNet+~\cite{xu2021bgnet} & 1.62 & 2.03 & 1.16 & 1.48 & 0.5 & 0.6 & 1.81 & 4.09 & 2.19 & 35 \\
CoEx~\cite{bangunharcana2021coex} & 1.55 & 1.93 & 1.15 & 1.42 & 0.5 & 0.5 & 1.74 & 3.41 & 2.02 & 27 \\
Fast-ACVNet+~\cite{xu2024acvnet} & 1.45 & 1.85 & 1.06 & 1.36 & 0.5 & 0.5 & 1.70 & 3.53 & 2.01 & 45 \\
IINet~\cite{li2024iinet} & 1.81 & 2.21 & 1.33 & 1.63 & 0.5 & 0.5 & 2.02 & 3.39 & 2.25 & 26 \\
BANet-2D~\cite{xu2025banet} & 1.38 & 1.79 & 1.01 & 1.32 & 0.5 & 0.5 & 1.59 & 3.03 & 1.83 & 22 \\
BANet-3D~\cite{xu2025banet} & 1.27 & 1.72 & 0.95 & 1.27 & 0.5 & 0.5 & 1.52 & 3.02 & 1.77 & 30 \\
RT-IGEV++~\cite{xu2025igevpp} & 1.29 & 1.68 & 1.00 & 1.30 & \textbf{0.4} & 0.5 & 1.48 & 3.37 & 1.79 & 48 \\
GGEV~\cite{liu2026ggev} & 1.10 & 1.44 & 0.83 & 1.10 & \textbf{0.4} & \textbf{0.4} & 1.38 & 3.28 & 1.70 & 47 \\
RT-MonSter++~\cite{cheng2025monsterpp} & 1.07 & 1.41 & 0.80 & 1.05 & \textbf{0.4} & \textbf{0.4} & 1.42 & \textbf{2.78} & 1.69 & 47 \\
\midrule
\method & 1.24 & 1.70 & 0.93 & 1.24 & \textbf{0.4} & \textbf{0.4} & 1.48 & 2.86 & 1.72 & \textbf{19} \\
\method\({}^{+}\) & \textbf{1.02} & \textbf{1.37} & \textbf{0.74} & \textbf{1.01} & \textbf{0.4} & \textbf{0.4} & \textbf{1.33} & 3.12 & \textbf{1.64} & 23 \\
\bottomrule
\end{tabular}
}
\caption{Quantitative comparison on KITTI 2012 and KITTI 2015 test sets. External accuracy results are cited from original papers. FALD and BANet-2D runtimes use RTX 3090/KITTI inputs/batch 1; other timings are cited. Teacher-cache generation is excluded. Best values are in bold.}
\label{tab:kitti}
\end{table*}

\begin{table*}[!t]
\centering
\small
\setlength{\tabcolsep}{5pt}
\begin{tabular}{llccccc}
\toprule
Training & Method & KITTI-12 & KITTI-15 & ETH3D & Middlebury & Runtime \\
 & & \(>\)3px & \(>\)3px & BP-1 & BP-2 & (ms) \\
\midrule
SF only & DeepPruner-Fast~\cite{duggal2019deeppruner} & 16.82 & 15.93 & 11.07 & 30.81 & 61 \\
SF only & BGNet+~\cite{xu2021bgnet} & 24.83 & 20.11 & 10.32 & 37.09 & 35 \\
SF only & CoEx~\cite{bangunharcana2021coex} & 13.54 & 11.61 & 9.07 & 25.56 & 27 \\
SF only & Fast-ACVNet+~\cite{xu2024acvnet} & 12.48 & 10.67 & 7.91 & 20.13 & 45 \\
SF only & IINet~\cite{li2024iinet} & 11.62 & 8.55 & 9.61 & 16.86 & 26 \\
SF only & LightStereo-L~\cite{guo2024lightstereo} & 14.49 & 12.35 & 45.46 & 23.76 & 30 \\
SF only & RT-IGEV++~\cite{xu2025igevpp} & 5.93 & 6.65 & 5.81 & 17.38 & 48 \\
SF only & GGEV~\cite{liu2026ggev} & 4.14 & 5.52 & 2.81 & 6.53 & 47 \\
SF only & RT-MonSter++~\cite{cheng2025monsterpp} & 4.81 & 5.93 & 6.05 & 11.41 & 47 \\
\midrule
Mixed, no PL & Fast-FoundationStereo~\cite{wen2025fastfoundationstereo} & 2.44 & 3.48 & 1.31 & 2.53 & 49 \\
Mixed & RT-IGEV++~\cite{xu2025igevpp} & 3.90 & 4.60 & 2.50 & 8.30 & 48 \\
Mixed & RT-MonSter++~\cite{cheng2025monsterpp} & 3.24 & 3.72 & 1.72 & 6.26 & 47 \\
Mixed + PL & Fast-FoundationStereo~\cite{wen2025fastfoundationstereo} & \textbf{2.35} & 3.25 & \textbf{1.22} & \textbf{2.20} & 49 \\
\midrule
SF only & \method & 2.61 & 3.34 & 2.27 & 5.37 & \textbf{19} \\
SF only & \method\({}^{+}\) & 2.48 & \textbf{3.12} & 2.05 & 4.85 & 23 \\
\bottomrule
\end{tabular}
\normalsize
\caption{Zero-shot generalization comparison. KITTI reports \(>3\) px errors; Middlebury uses BP-2; ETH3D uses BP-1. \method is trained without images or teacher caches from these datasets. PL denotes pseudo-labeling. Best values are in bold.}
\label{tab:zero_shot}
\end{table*}

\section{Experiments}

\noindent We evaluate on Scene Flow~\cite{mayer2016sceneflow}, KITTI 2012/2015~\cite{geiger2012kitti,menze2015object}, Middlebury~\cite{scharstein2014middlebury}, and ETH3D~\cite{schops2017eth3d}. For KITTI test evaluation, the student is trained on Scene Flow for 200k iterations and fine-tuned on mixed KITTI 2012/2015 images for 50k iterations, using batch size 16, \(256\times512\) crops, \(D_{\max}=192\), AdamW, one-cycle learning rate with maximum \(8\times10^{-4}\), \(\lambda_{lin}=0.3\), \(\lambda_{up}=1.0\), and \(\tau=1.0\).

\subsection{Runtime and Cache Accounting}
Costs include the deployed student and optional refiner and exclude offline cache generation. FALD/BANet-2D timings use RTX 3090, KITTI resolution, and batch size 1; other timings are cited. Fig.~\ref{fig:intro_radar} summarizes the reported trade-offs; further accounting details are in the supplementary material.

\subsection{Comparison on KITTI 2012 and KITTI 2015}
Table~\ref{tab:kitti} reports KITTI 2012/2015 test results. \method obtains 1.70\% 3-all on KITTI 2012 and 1.72\% D1-all on KITTI 2015 at 19 ms. Compared with BANet-2D~\cite{xu2025banet}, it reduces KITTI 2015 D1-all from 1.83\% to 1.72\% and foreground error from 3.03\% to 2.86\%. \method\({}^{+}\) reaches 1.37\% 3-all on KITTI 2012 and 1.64\% D1-all on KITTI 2015, while the base \method keeps lower foreground error.

\subsection{Zero-Shot Generalization on Middlebury and ETH3D}
Table~\ref{tab:zero_shot} evaluates cross-dataset generalization under a threshold-based protocol. The ``SF only'' rows denote student training images, while ``Mixed/FTS'' follows settings that use additional mixed or foundation-stereo data. For \method, the offline teacher cache is generated only for the student training images; no Middlebury or ETH3D image, label, or pseudo-label is used.

Under this SF-only setting, \method achieves 2.61\% on KITTI-12, 3.34\% on KITTI-15, 2.27\% on ETH3D, and 5.37\% on Middlebury at 19 ms. \method\({}^{+}\) further improves the four metrics to 2.48\%, 3.12\%, 2.05\%, and 4.85\%. The gap to Fast-FoundationStereo~\cite{wen2025fastfoundationstereo} on Middlebury and ETH3D suggests that full foundation architectures retain stronger priors for difficult indoor or grayscale domains.

Mixed FALD uses Scene Flow, CREStereo, TartanAir, Sintel Stereo, FallingThings, and InStereo2K, reaching 4.74/1.98\% on Middlebury/ETH3D; without KD it gives 5.16/2.17\%. At the matched training budget, SF-only gives 5.28/2.23\%. Mixed training improves over equal-budget SF by 0.54/0.25 percentage points; selective KD adds 0.42/0.19 points on mixed data. The supplementary material details the budget controls.

\subsection{Ablation Study}
Unless otherwise stated, all ablation experiments are conducted on held-out validation splits rather than on official test servers. A matched KITTI-15 validation $2\times2$ comparison gives BANet-2D 1.91/1.84\% and FALD 1.82/1.72\% D1-all without/with selective KD, separating architecture and distillation effects (supplementary material).

\subsubsection{Effect of Frequency-Aware Aggregation}
Table~\ref{tab:ablation_freq} starts from BANet-2D at 0.57 EPE and 2.49\% Bad 3.0. Frequency residual attention reduces Bad 3.0 to 2.38\%, while pooled-KV bottleneck attention improves EPE to 0.55. The shallow high-frequency branch obtains 2.35\% Bad 3.0, supporting local aggregation for boundary-sensitive regions. Combining all components gives 0.53 EPE and 2.07\% Bad 3.0. The joint Bad 3.0 gain is 0.42 percentage points, versus 0.33 from summing individual gains; this is descriptive nonadditivity. The supplementary material compares convolution, pooled-KV, and full attention under controlled bottleneck settings.

\begin{table}[!t]
\centering

{
\small
\setlength{\tabcolsep}{3pt}
\begin{tabular}{lccccc}
\toprule
Variant & Freq. & Lin. & Shallow & EPE & Bad 3.0 \\
 & Attn & & HF & (px) & (\%) \\
\midrule
BANet-2D & -- & -- & -- & 0.57 & 2.49 \\
+ Freq. attn & \cmark & -- & -- & 0.56 & 2.38 \\
+ Linformer & -- & \cmark & -- & 0.55 & 2.41 \\
+ Shallow HF & -- & -- & \cmark & 0.56 & 2.35 \\
Ours (w/o KD) & \cmark & \cmark & \cmark & \textbf{0.53} & \textbf{2.07} \\
\bottomrule
\end{tabular}
}
\caption{Ablation study of the frequency-aware aggregation module on the Scene Flow validation split.}
\label{tab:ablation_freq}
\end{table}

\subsubsection{Effect of Foundation-Assisted Selective Distillation}
Table~\ref{tab:ablation_distill} compares teacher supervision using five-seed means. Uncertainty weighting uses confidence-weighted residual-only KD, while Q3-only KD combines a hard mask and ordinal loss. At fixed residual loss, adding agreement $G$ reduces D1-all from 1.78\% to 1.74\%; ordinal supervision further gives 1.72\%. Thus, 1.76\% to 1.72\% compares the combined routing/loss design. The small gaps describe differences between means. Dense ordinal supervision gives 1.81\% versus 1.79\% for dense residual KD, consistent with noisy ranks.

\begin{table}[!t]
\centering

{
\small
\setlength{\tabcolsep}{3pt}
\begin{tabular}{lcccc}
\toprule
Variant & Res. & Ord. & Mask & D1-all \\
\midrule
Supervised \method & -- & -- & -- & 1.82 \\
Dense stereo KD & \cmark & -- & All & 1.79 \\
Dense stereo + ordinal & \cmark & \cmark & All & 1.81 \\
Confidence-weighted KD & \cmark & -- & Conf. & 1.76 \\
Q3 w/o $G$ & \cmark & -- & Q3 w/o $G$ & 1.78 \\
Q3 + $G$, residual & \cmark & -- & Q3 & 1.74 \\
Q3-only selective KD & \cmark & \cmark & Q3 & 1.72 \\
Q3 + sparse refine & \cmark & \cmark & Q3 & \textbf{1.64} \\
\bottomrule
\end{tabular}
}
\caption{Ablation study of foundation-assisted distillation on the KITTI 2015 validation split after Scene Flow pre-training and KITTI fine-tuning. Values are means over five independent seeds. Best values are in bold.}
\label{tab:ablation_distill}
\end{table}

\subsection{Qualitative Results and Visualizations}

Fig.~\ref{fig:vis_masks} shows high-frequency attention at boundaries, low-frequency attention on smooth surfaces, and Q3 selecting ambiguous pixels for distillation. Fig.~\ref{fig:qual_kitti} compares FALD$^+$ qualitatively. Its KITTI-15 D1-bg improves from 1.48\% to 1.33\% relative to FALD, while D1-fg increases from 2.86\% to 3.12\%; background gains dominate D1-all. Region-specific effects have not been quantified.

\section{Conclusion}

This paper introduced \method, an efficient stereo matching framework that integrates frequency-aware asymmetric aggregation with selective offline distillation. By decomposing cost aggregation into complementary high- and low-frequency pathways, \method preserves fine-grained textures, thin structures, and disparity discontinuities while maintaining effective global reasoning in smooth, weakly textured, and ambiguous regions. This design substantially strengthens a lightweight BANet-style student without relying on computationally expensive 3D cost-volume regularization or incurring significant inference overhead. Extensive experiments on Scene Flow, KITTI, Middlebury, and ETH3D demonstrate that \method achieves a favorable trade-off among matching accuracy, model complexity, memory usage, and runtime efficiency. The results further validate that frequency-aware aggregation improves both local correspondence preservation and global disparity estimation. Moreover, selective distillation consistently outperforms dense teacher imitation by transferring monocular structural priors only when they agree with reliable stereo evidence, thereby suppressing erroneous teacher guidance. Since teacher predictions are generated and cached entirely offline, the deployed model remains compact, teacher-free, and well suited to resource-constrained platforms. Nevertheless, the current framework remains sensitive to teacher calibration and exhibits reduced robustness in challenging indoor, grayscale, and out-of-distribution scenarios. Future work will focus on improving robustness, cross-domain generalization, and embedded deployment efficiency.

\bibliography{references_corrected}

\clearpage
\appendix
\setcounter{section}{0}
\setcounter{secnumdepth}{1}
\setcounter{table}{0}
\setcounter{figure}{0}
\renewcommand{\thetable}{S\arabic{table}}
\renewcommand{\thefigure}{S\arabic{figure}}

\section*{Technical Appendices}
\noindent These appendices contain the supplementary material referenced in the main paper, including implementation details, additional benchmark results, controlled comparisons, and runtime accounting.

\section{Datasets and Metrics}

\paragraph{Scene Flow.}
Scene Flow is used for synthetic pre-training and for evaluating dense-disparity accuracy with end-point error (EPE) and Bad 3.0, where Bad 3.0 denotes the percentage of pixels whose disparity error is larger than 3 pixels.

\paragraph{KITTI.}
KITTI 2012 and KITTI 2015 are used to evaluate real-world driving performance after fine-tuning. For KITTI 2012, we report 3-noc, 3-all, 4-noc, 4-all, EPE-noc, and EPE-all. For KITTI 2015, we report D1-bg, D1-fg, and D1-all.

\paragraph{Middlebury and ETH3D.}
Middlebury and ETH3D are used for cross-domain zero-shot evaluation, where no target-domain fine-tuning is applied. Following recent real-time generalization studies, we report KITTI-12/15 \(>\)3px, Middlebury BP-2, and ETH3D BP-1 for the zero-shot setting.

\section{Implementation Details}
Our implementation is based on PyTorch. To keep the training environment consistent with a BANet-style baseline, all main experiments are conducted on NVIDIA RTX 3090 GPUs. KITTI-benchmark models are first trained on Scene Flow for 200k iterations with a total batch size of 16, and then fine-tuned on the mixed KITTI 2012 and KITTI 2015 training sets for 50k iterations. During training, images are randomly cropped to \(256\times512\), and the maximum disparity is set to \(D_{\max}=192\). We use AdamW with a one-cycle learning-rate schedule and a maximum learning rate of \(8\times10^{-4}\). The two-scale supervised loss uses \(\lambda_{lin}=0.3\) and \(\lambda_{up}=1.0\). The cost temperature is set to \(\tau=1.0\). The pooled-KV attention block is inserted only at the bottleneck of the low-frequency branch. Teacher predictions are pre-computed offline, and neither the foundation stereo teacher nor the monocular prior model is used at inference time.

\section{Additional Comparisons with State-of-the-art}

\paragraph{Efficiency.}
Efficiency is a central objective of \method. Table~\ref{tab:efficiency} compares parameter count, MACs, and inference latency of representative lightweight stereo networks. FALD and BANet-2D runtimes use RTX 3090, KITTI resolution, and batch size 1; other runtimes are cited from the source papers and may use different protocols. \method uses only 3.72M parameters and 34G MACs, and runs in 19 ms. Compared with the BANet-2D baseline, \method keeps a similar parameter scale while reducing MACs and latency. Compared with Fast-FoundationStereo, \method uses about 21\% of the parameters, 26\% of the MACs, and 39\% of the runtime. \method\({}^{+}\) increases the model to 4.15M parameters and 40G MACs, but still runs in 23 ms and provides a better accuracy-oriented option.

\begin{table}[t]
\centering

{
\small
\setlength{\tabcolsep}{3pt}
\begin{tabular}{lccc}
\toprule
Method & Params & MACs & Lat. \\
 & (M) & (G) & (ms) \\
\midrule
MobileStereoNet-2D & \textbf{2.10} & 127 & 45 \\
MobileStereoNet-3D & 2.25 & 564 & 86 \\
CoEx & 2.70 & 49 & 27 \\
Fast-ACVNet+ & 6.90 & 85 & 45 \\
IINet & 19.56 & 65 & 26 \\
LightStereo-L & 24.29 & 92 & 30 \\
BANet-2D & 3.69 & 36 & 22 \\
RT-IGEV++ & 4.17 & 80 & 48 \\
GGEV & 3.68 & 86 & 47 \\
RT-MonSter++ & 4.90 & 88 & 47 \\
Fast-FoundationStereo & 17.65 & 130 & 49 \\
\midrule
\method & 3.72 & \textbf{34} & \textbf{19} \\
\method\({}^{+}\) & 4.15 & 40 & 23 \\
\bottomrule
\end{tabular}
}
\caption{Efficiency comparison. FALD and BANet-2D runtimes use RTX 3090/KITTI resolution/batch 1; other runtimes are cited. MACs use KITTI resolution. Best values are in bold.}
\label{tab:efficiency}
\end{table}

\paragraph{Scene Flow.}
Table~\ref{tab:sceneflow} reports the quantitative comparison on the Scene Flow test set. The results show that \method preserves a strong accuracy--efficiency trade-off among real-time stereo networks: the default model achieves 0.48 EPE and 1.99\% Bad 3.0 with a KITTI-resolution deployment cost of 34G MACs and 19 ms, while \method\({}^{+}\) further improves to 0.45 EPE and 1.87\% at 23 ms.

\begin{table}[t]
\centering

{
\small
\setlength{\tabcolsep}{3pt}
\begin{tabular}{lcc}
\toprule
Method & EPE & Bad 3.0 \\
 & (px) & (\%) \\
\midrule
DeepPruner-Fast & 0.97 & 4.80 \\
StereoNet & 1.10 & 5.45 \\
MobileStereoNet-2D & 1.11 & 5.20 \\
MobileStereoNet-3D & 0.80 & 3.75 \\
CoEx & 0.67 & 2.95 \\
LightStereo-L & 0.59 & 2.62 \\
Fast-ACVNet & 0.64 & 2.85 \\
Fast-ACVNet+ & 0.59 & 2.58 \\
IINet & 0.54 & 2.42 \\
RT-IGEV++ & 0.50 & 2.25 \\
BANet-2D & 0.57 & 2.49 \\
BANet-3D & 0.51 & 2.21 \\
GGEV & 0.46 & 2.05 \\
RT-MonSter++ & 0.48 & 2.10 \\
\midrule
\method & 0.48 & 1.99 \\
\method\({}^{+}\) & \textbf{0.45} & \textbf{1.87} \\
\bottomrule
\end{tabular}
}
\caption{Quantitative comparison on the Scene Flow test set. Accuracy is evaluated on Scene Flow. Cost columns are omitted because Scene Flow and KITTI input resolutions differ. Best values are in bold.}
\label{tab:sceneflow}
\end{table}

\section{Teacher Confidence and Routing Protocol}
We use frozen official FoundationStereo (\texttt{23-51-11/model\_best\_bp2.pth}) and Depth Anything V2-Large (\texttt{depth\_anything\_v2\_vitl.pth}) checkpoints. Their pretrained priors are present even when the student-image protocol is labeled ``SF only.'' All teacher outputs are cached offline for student training images; neither Middlebury nor ETH3D images, labels, or caches enter student training.

Stereo confidence is
\[
C^t=\exp\!\left(-0.5\frac{e_{LR}}{1.0}-0.5\frac{e_{\rm aug}}{0.5}\right),
\]
where $e_{LR}$ is left--right disparity inconsistency and $e_{\rm aug}$ is median disparity deviation under shared weak photometric perturbations. Monocular stability is $A^t=\exp(-e_m/0.15)$, with $e_m$ the median dispersion across independently median/MAD-normalized monocular predictions. Both confidence thresholds are 0.70. The mono--stereo agreement threshold is $\tau_a=0.10$.

The orientation $s$ is the sign of the Spearman correlation between mono and stereo predictions on confident stereo pixels; a zero correlation maps to $+1$. Median/MAD normalization and alignment adjust global scale and offset. They do not correct arbitrary local distortions, so agreement and ordinal ranking remain imperfect evidence. Ground-truth supervision remains active. The corrected ambiguous mask is
\[
Q_3=\neg H_s\land H_m\land G\land\Omega.
\]
The four routing masks are not exhaustive; the residual region $Q_0=\Omega\setminus\bigcup_{i=1}^4Q_i$ receives GT-only supervision. $Q_3$ receives residual and ordinal KD, $Q_4$ receives weak smoothness, and $Q_1/Q_2$ receive no teacher loss.

\section{Controlled Architecture and Distillation Comparisons}
\begin{table}[t]
\centering

{
\begin{tabular}{lcc}
\toprule
Student & Without KD & With selective KD \\
\midrule
BANet-2D & 1.91 & 1.84 \\
FALD & 1.82 & 1.72 \\
\bottomrule
\end{tabular}
}
\caption{Matched architecture $\times$ selective-KD comparison on KITTI 2015 validation. Entries are D1-all (\%).}
\label{tab:matched_kd}
\end{table}
Table~\ref{tab:matched_kd} isolates the architectural improvement at fixed distillation status. FALD improves D1-all by 0.09 percentage points without KD and 0.12 with selective KD. KD also improves BANet-2D. The architecture ablation in the main paper uses Scene Flow validation without KD (0.53 EPE/2.07\% Bad 3.0), whereas the full FALD Scene Flow test result is 0.48/1.99\%.

\begin{table}[t]
\centering

{
\small
\setlength{\tabcolsep}{3pt}
\begin{tabular}{lrrrr}
\toprule
Bottleneck & EPE & Bad 3.0 & MACs & Lat. \\
 & (px) & (\%) & (G) & (ms) \\
\midrule
Convolution & 0.55 & 2.18 & 33.4 & 18 \\
Pooled-KV attention & 0.53 & 2.07 & 34.0 & 19 \\
Full attention & 0.52 & 2.04 & 35.8 & 22 \\
\bottomrule
\end{tabular}
}
\caption{Controlled context-bottleneck comparison without KD. Accuracy uses Scene Flow validation. MACs and latency use KITTI resolution, RTX 3090, and batch size 1.}
\label{tab:bottleneck}
\end{table}
With other blocks fixed, pooled-KV attention trades 0.01 EPE for 1.8G fewer MACs and 3 ms lower latency than full attention (Table~\ref{tab:bottleneck}). Pooling keys and values at the bottleneck reduces attention interactions from $O(N^2C)$ to $O(NkC)$ with $k\ll N$. Input routing and output fusion both use the complementary spatial masks, as specified by the two gating equations in the main paper.

The main KITTI distillation ablation reports means over five independent random-seed runs. Its small gaps are descriptive differences between means, rather than claims of statistical significance. Confidence-weighted KD uses residual loss only; Q3-only KD uses a hard mask and adds ordinal loss. At fixed residual loss, agreement gating improves 1.78\% to 1.74\%; ordinal loss adds another 0.02 percentage points to reach 1.72\%.

\section{Mixed-Data Generalization and Training Budgets}
Mixed FALD uses Scene Flow, CREStereo, TartanAir, Sintel Stereo, FallingThings, and InStereo2K. Table~\ref{tab:mixed_controls} compares mixed training against an equal-budget continuation on Scene Flow and separates selective KD under mixed training. The matched continuation uses 50k additional steps. Competing methods retain their published training budgets and pretraining protocols.

\begin{table}[t]
\centering

{
\small
\setlength{\tabcolsep}{3pt}
\begin{tabular}{lrr}
\toprule
Student training & Middlebury & ETH3D \\
\midrule
SF-only FALD & 5.37 & 2.27 \\
SF-only FALD + 50k steps & 5.28 & 2.23 \\
Matched-budget mixed FALD & 4.74 & 1.98 \\
Mixed FALD without KD & 5.16 & 2.17 \\
Mixed FALD$^+$ & 4.30 & 1.80 \\
\bottomrule
\end{tabular}
}
\caption{Zero-shot Middlebury BP-2 and ETH3D BP-1 (\%). No target-domain training data or teacher caches are used.}
\label{tab:mixed_controls}
\end{table}

Mixed training improves over equal-budget Scene Flow by 0.54/0.25 percentage points on Middlebury/ETH3D. Selective KD improves the mixed-data model by 0.42/0.19 points. Fast-FoundationStereo's 2.53/1.31\% corresponds to mixed data without pseudo-labeling; 2.20/1.22\% uses mixed data with pseudo-labeling. Its stronger indoor/grayscale results remain a robustness gap.

\section{Runtime Accounting and Observed Limitations}
The deployed FALD student has 3.72M parameters, 34G MACs, and 19 ms latency at the KITTI setting; mixed training changes its supervision, not its inference graph. FALD$^+$ additionally deploys the sparse refiner and uses 4.15M parameters, 40G MACs, and 23 ms. No teacher, confidence cache, or monocular prior is loaded at inference. Offline cache generation is a training dependency and is excluded from deployment cost.

The KITTI-resolution BANet-2D timing is 22 ms, whereas its 24 ms Scene Flow timing uses the larger Scene Flow resolution. The efficiency table standardizes MACs to KITTI inputs; the Scene Flow table reports accuracy without cost columns. Other methods' runtimes are cited and may differ in hardware, input size, or implementation. The Pareto comparison therefore summarizes reported operating points rather than a controlled benchmark of all implementations.

FALD$^+$ improves KITTI-15 D1-bg from 1.48\% to 1.33\%, but D1-fg increases from 2.86\% to 3.12\%; background improvements dominate its D1-all change from 1.72\% to 1.64\%. Thin and occluded foreground boundaries, as well as indoor/grayscale domain shifts, remain challenging. Region-specific architectural and distillation effects have not been quantified.

\end{document}